\documentclass[conference,10pt]{IEEEtran}
\usepackage[T1]{fontenc}
\usepackage[utf8]{inputenc}
\usepackage{pgfplots}
\usepackage[binary-units=true]{siunitx}
\DeclareSIUnit{\bits}{bits}
\usepackage{amssymb}
\usepackage{subcaption} %
\usepackage{amsmath}
\usepackage{amsthm}
\usepackage{mathtools}
\usepackage{array}
\usepackage[noadjust]{cite}
\usepackage{pdfpages}
\usepackage{tikz}
\usepackage[bookmarks=false]{hyperref}
\usepackage[acronym]{glossaries}
\usepackage{hhline}
\usepackage{multirow}
\usepackage{siunitx}
\DeclareUnicodeCharacter{2212}{−}
\usepgfplotslibrary{groupplots,dateplot}
\usetikzlibrary{patterns,shapes.arrows}
\pgfplotsset{compat=newest}
\usepackage[ruled,vlined]{algorithm2e}
\usepackage{todonotes}
\newcommand{\comment}[1]{}

\SetKwInput{KwInput}{Input}                %
\SetKwInput{KwInit}{Initialization}                %
\SetKwInput{KwVNU}{Variable Node Update}
\SetKwInput{KwFNU}{Factor Node Update}
\SetKwInput{KwFtoV}{Factor to Variable} 
\SetKwInput{KwVtoF}{Variable to Factor}
\SetKwInput{KwPost}{Estimate Posterior Distribution}
\SetKwInput{KwDamp}{Damping}
\DeclareSIUnit{\kmph}{kmph}
\newacronym{SCMA}{SCMA}{Sparse Code Multiple Access}
\newacronym{VEP}{VEP}{Vector Expectation Propagation}
\newacronym{VAMP}{VAMP}{Vector Approximate Message Passing}
\newacronym{OAMP}{OAMP}{Orthogonal Approximate Message Passing}
\newacronym{RE}{RE}{Resource Elements}
\newacronym{CB}{CB}{CodeBook}
\newacronym{FEC}{FEC}{Forward Error Coding}
\newacronym{BS}{BS}{Base Station}
\newacronym{AWGN}{AWGN}{Additive White Gaussian Noise}
\newacronym{VI}{VI}{Variational Inference}
\newacronym{KL}{KL}{Kullback-Lieber}
\newacronym{VN}{VN}{Variable Node}
\newacronym{FN}{FN}{Factor Node}
\newacronym{SVD}{SVD}{Singular Value Decomposition}
\newacronym{MMSE}{MMSE}{Minimum Mean Square Error}
\newacronym{SNR}{SNR}{signal-to-noise ratio}
\newacronym{CSI}{CSI}{Channel State Information}
\newacronym{BER}{BER}{Bit Error Rate}
\newacronym{SER}{SER}{Symbol Error Rate}
\newacronym{OFDM}{OFDM}{Orthogonal Frequency-Division Multiplexing}
\newacronym{MU-MIMO}{MU-MIMO}{Multi-User Multiple-Input Multiple-Output}
\newacronym{LLRs}{LLRs}{Log-Likelihood Ratio}
\newacronym{LDPC}{LDPC}{Low Density Parity Check}
\newacronym{SISO}{SISO}{Soft-Input Soft-Output}
\newacronym{AMP}{AMP}{Approximate Message Passing}
\newacronym{LMMSE}{LMMSE}{Linear Minimum Mean Square Error}
\newacronym{IDD}{IDD}{Iterative Detection and Decoding}
\newacronym{MUI}{MUI}{Multi-User Interfernce}
\newacronym{MP}{MP}{Message Passing}
\newacronym{EP}{EP}{Expectation Propagation}

\newacronym{GaBP}{GaBP}{Gaussian Belief Propagation}
\newacronym{BP}{BP}{Belief Propagation}
\newacronym{MI}{MI}{Mutual information}
\newacronym{BCE}{BCE}{Binary Cross Entropy}
\newacronym{CCE}{CCE}{Categorical Cross Entropy}

\newacronym{GNN}{GNN}{Graph Neural Networks}
\newacronym{CNN}{CNN}{Convolutional Neural Networks}
\newacronym{DNN}{GNN}{Deep Neural Networks}
\newacronym{GATs}{GATs}{Graph Attention Networks}
\newacronym{GRU}{GRU}{Gated Reccurent Units}
\newacronym{ReLU}{ReLU}{Rectified Linear Units}

\newlength{\dhatheight}

\usepackage{eso-pic}
\newcommand{\ieeenotice}{\AddToShipoutPictureBG*{\AtPageLowerLeft{\put(\LenToUnit{0.08\paperwidth},\LenToUnit{0.45cm}){\parbox[b]{0.84\paperwidth}{\scriptsize\centering \copyright~2024 IEEE. Personal use of this material is permitted. Permission from IEEE must be obtained for all other uses, in any current or future media, including reprinting/republishing this material for advertising or promotional purposes, creating new collective works, for resale or redistribution to servers or lists, or reuse of any copyrighted component of this work in other works.\\ Accepted version. Published in Proc.\ IEEE SPAWC 2024, pp.~561--565, DOI: 10.1109/SPAWC60668.2024.10694358.}}}}}
\IEEEoverridecommandlockouts
\begin{document}
\bstctlcite{IEEEexample:BSTcontrol}

\begin{NoHyper}
\title{Graph Neural Networks versus Gated Recurrent Units Only for approximate bayesian MU-MIMO detectors}

\author{
\IEEEauthorblockN{Arthur Michon, Charly Poulliat\\
\IEEEauthorblockA{INP-ENSEEIHT, 31000 Toulouse, France}
arthur.michon@toulouse-inp.fr, charly.poulliat@enseeiht.fr
}
\and
    
    \IEEEauthorblockN{Antonio Maria Cipriano}
    \IEEEauthorblockA{\textit{THALES SIX GTS},    Gennevilliers, France \\
    antonio.cipriano@thalesgroup.com}
\thanks{This work has been funded by the French National Research Agency project EVASION, grant reference ANR-20-CE25-0008-01, and in part by the ANR under the
France 2030 program, grant "NF-PERSEUS: ANR-22-PEFT0004".}}

\maketitle
\ieeenotice

\begin{abstract}
Multi-User Multiple-Input Multiple-Output (MU-MIMO) communications is one of the technological cornerstones of cellular systems, starting from 4G, up to 5G and beyond. 
Representation of this kind of transmission via a factor graph has been proven to be an effective way to define message-passing algorithms for detection. These algorithms may be classified into two main categories. The first class relies on vector message passing algorithms such as \gls{VEP}, \gls{VAMP} for example. This approach offers great performance at the cost of high computational complexity. The second class is composed of scalar message-passing algorithms on the graph that aim to reduce the complexity at the cost of performance degradation. Both of these approaches use some approximations during inference to estimate the posterior symbol distribution. Machine learning has received growing attention to cope with these approximations. In this work, we investigate the hybrid use of \gls{GNN}, which can exploit the bipartite graph structure of the transmission, and \gls{GRU}, which can exploit the long-term dependency throughout the iterative process. We show that, contrarily to AMP, for VEP the GNN aggregation step has only a limited contribution to the overall performance and can be skipped to substantially reduce the algorithm complexity.
\end{abstract}

\glsresetall

\section{Introduction} 
\label{sec:introduction}

\gls{MU-MIMO} communications play a crucial role in fulfilling the throughput demands of 5G systems and beyond. The use of multiple antennas improves the spectral efficiency at the cost of higher complexity and \gls{MUI}. The current most widely used detectors are based on \gls{LMMSE} which are usually unable to deal with spatial correlations between users.

Recently, graph representations of \gls{MU-MIMO} systems have received growing attention. These systems can be represented by factor graphs which are a subclass of bipartite graphs with two kinds of nodes called factor nodes and variable nodes respectively. The algorithms studied in this paper define both learned and non-learned messages between the nodes of this graph. 

This study aims to improve message-passing algorithms rooted in Bayesian inference which may be separated into two main categories. The ones with scalar computations such as \gls{AMP} \cite{donohoAMP} or \gls{EP} \cite{minka2013expectation}, which process each receiving antenna independently, and the ones which process joint inference on the receiving antennas such as \gls{VAMP} \cite{VAMPrangan}, \gls{OAMP} \cite{OAMPping}, \gls{VEP} \cite{minka2013expectation, EP, santos2019self}. The second approach offers better performance at the price of higher complexity.

Machine learning has received a growing interest in improving the detector performance in \gls{MU-MIMO} communications. Two main categories of machine learning strategies can be identified. 
The first approach is to unfold the message-passing-based detector (iterative by nature) and learn optimal parameters such as the damping coefficients, which is a parameter that aims to slow down the convergence of the algorithm to find a better optimum. This was used in \cite{zhangHypernet} for \gls{VEP}. This approach has also been employed for \gls{AMP} detection in \cite{learnedAMP} and \cite{OAMP-Net2}. 
The other approach is to replace whole blocks of the detectors with neural networks. For example, \cite{honkala2021deeprx} introduces the use of \gls{CNN} to jointly perform equalization and \gls{LLRs} estimation of the transmitted bits.
In \cite{Pratik_2021}, the authors use the attention mechanism \cite{vaswani2017attention} for \gls{MU-MIMO} detection, and \cite{oshea2017deep} proposes to replace the whole transceiver with an auto-encoder. 
Recently, \gls{GNN} have drawn increasing attention in physical layer communication. The aim is to exploit the bipartite graph structure of the transmission. The authors of \cite{cammerer2022graph} use \gls{GNN} for channel decoding. For \gls{MU-MIMO} detection \cite{scotti2020graph} introduces a detector fully based on GNN, \cite{he2023gnnenhanced,he2023messageGAMPnet} improve AMP, and \cite{kosasih2022graph} presents and analyze GEPnet which improves \gls{VEP}.

In this paper, we investigate the architecture of \gls{GNN} based demapper proposed in the literature \cite{scotti2020graph,kosasih2022graph,he2023messageGAMPnet} for different iterative message passing receivers to have a better understanding of the algorithm's dynamics. This allows us to reduce the model's size for some schemes. Also, we can improve the state-of-the-art by adding some information about the estimated distribution from the previous auto-iteration to the neural network. %

\section{System Model} 
\label{sec:modele}

\subsection{MU-MIMO Transceiver}
We consider a \gls{MU-MIMO} system with $N_t$ users equipped with one antenna transmitting to a \gls{BS} with $N_{BS}$ receiving antennas. At the transmitter, for each user, message bits are encoded using a \gls{FEC} code and then independently mapped to a zero mean constellation $\Omega$ using the function $\pi : \mathbb{F}_2^J\rightarrow \Omega \subset \mathbb{C}$, where $|\Omega|=M, \; J=log_2(M)$, and $\mathbb{F}_2$ is the binary finite field. For simplicity, we also assume the same constellation for all users, but it can be different for each user in practice. For any user $k\in\{1,..,N_t\}$, $J$ coded bits $\mathbf{c}_k = [ c_{k,1},..,c_{k,J}]$ are mapped to a complex symbol $\Tilde{x_k}\in \Omega$. The signal received at the \gls{BS} can be written as
\begin{equation}
    \Tilde{\mathbf{y}} = \Tilde{\mathbf{H}}\Tilde{\mathbf{x}}+\mathbf{n}
\end{equation}
where $\Tilde{\mathbf{y}} =[y_1,..,y_{N_{BS}}]^T\in \mathbb{C}^{N_{BS}\times 1} $ and  $\Tilde{\mathbf{x}} =[x_1,..,x_{N_t}]^T\in \mathbb{C}^{N_t\times 1} $ are respectively the received and the emitted signals, $\Tilde{\mathbf{H}} =[[\Tilde{h}_{r,k}]_{k=1..N_t}]_{r=1..N_{BS}}\in \mathbb{C}^{N_{BS}\times N_t}$, where $\Tilde{h}_{r,k}$ represents the effective channel between user $k$ and  the $r$-th \gls{BS} antenna. 
$\mathbf{n} \sim \mathcal{CN} (0,\Tilde{\sigma}^2 I_{N_{BS}}) $ represents the zero mean complex circular \gls{AWGN} with covariance matrix $\Tilde{\Sigma}=\Tilde{\sigma}^2\mathbf{I}_{N_{BS}}$, where $\mathbf{I}_{N_{BS}}$ is the identity matrix of size $N_{BS}$. 
The well-known real equivalent of the model is considered throughout this paper. This model is $\mathbf{x} = [\mathbf{Re}(\Tilde{\mathbf{x}})^T \; \mathbf{Im}(\Tilde{\mathbf{x}})^T]\in \mathbb{R}^{2N_t\times 1}$, $\mathbf{y} = [\mathbf{Re}(\Tilde{\mathbf{y}})^T \; \mathbf{Im}(\Tilde{\mathbf{y}})^T]\in \mathbb{R}^{2N_{BS}\times 1}$ and
$\mathbf{H} = \begin{bmatrix}  \mathbf{Re}(\Tilde{\mathbf{H}}) & -\mathbf{Im}(\Tilde{\mathbf{H}}) \\  \mathbf{Im}(\Tilde{\mathbf{H}}) & \mathbf{Re}(\Tilde{\mathbf{H}})\end{bmatrix} \in \mathbb{R}^{2N_{BS}\times 2N_t}$. Note that the noise variance is now $\sigma^2 = \Tilde{\sigma}^2/2$. Throughout this document, the number of users and receiving antennas is written as $K=2N_t$ and $N_r=2N_{BS}$ respectively.

\begin{figure}[tb]
\centering
\begin{subfigure}{.5\textwidth}
  \centering
  \includegraphics[width=0.95\linewidth]{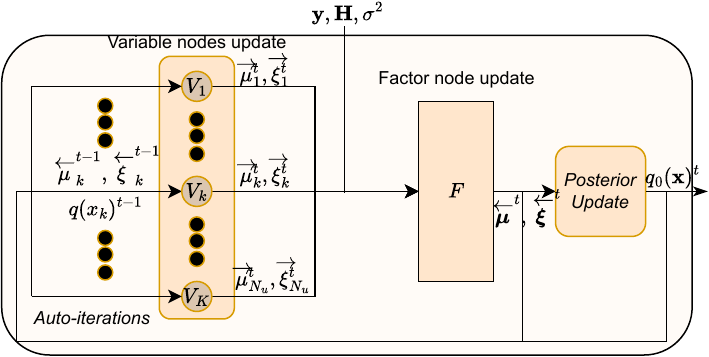}
  \caption{\gls{VEP} update}
  \label{fig:sub1}
\end{subfigure}%
\hfill
\begin{subfigure}{.5\textwidth}
  \centering
  \includegraphics[width=0.95\linewidth]{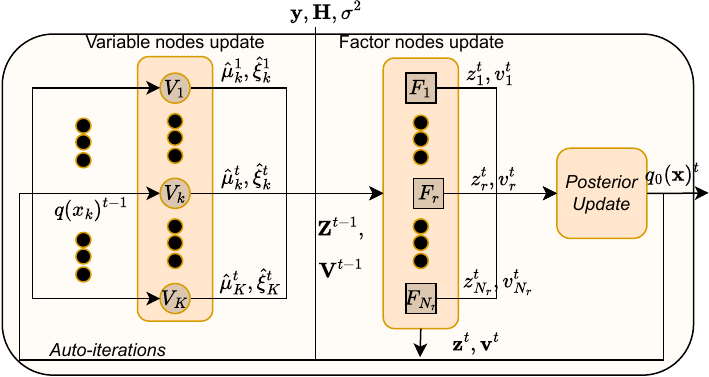}
  \caption{\gls{AMP} update}
  \label{fig:sub2}
\end{subfigure}
\caption{Detailed view of variables exchanged during auto-iterations}
\label{fig:algs}
\end{figure}

\subsection{Message passing based detectors}
Direct computation of $p(\mathbf{x}|\mathbf{y})$ has prohibitive complexity. The following detection algorithms aim to compute a distribution $q(.)$ that minimizes the inclusive \gls{KL} divergence to approximate $p(.)$. Classically, this minimization problem is done considering that $q(.)$ is taken from an exponential distribution family. In most application applications, we consider the family of Gaussian distributions. The resulting optimal distribution is noted $q_0(.)$.

A \gls{MU-MIMO} transmission can be represented as a fully connected factor graph $G(E,V,F)$ where the antennas at the \gls{BS} are the \gls{FN} $F$ and the \gls{VN} $V$ are the different users. With scalar message passing algorithms such as \gls{BP}, \gls{AMP}, or \gls{EP}, each antenna at the \gls{BS} is treated independently, and iteratively exchanges messages with every user, leading to $N_r$ \gls{FN} and $K$ \gls{VN}. 
Algorithms such as \gls{VAMP}, \gls{VEP}, or \gls{OAMP} perform joint inference on the antennas for the detection. For these algorithms, only one \gls{FN}, where the spatial equalization step is performed, exchanges messages with the $K$ variable nodes in an iterative manner. %
Figure \ref{fig:algs} illustrates these two algorithms. On both subfigures, the squares with labels containing an $F$ are the factor nodes. 
\gls{VEP} is presented in Algorithm~\ref{alg:VEP} following \cite{minka2013expectation, EP}. 
\gls{VEP} comes from a vector representation of the posterior probability:
\begin{equation}
    q_0(\mathbf{x}| \mathbf{y}) \propto \prod_{k=1}^K q_0(x_k) \prod_{k=1}^K q_0(x_k|\mathbf{y})    \label{eq:FactoqVEP}
\end{equation}
$q_0(x_k)$ is the a priori probability on the variable node $k$. 
We assume $\forall k, q_0(x_k)=p_0(x_k) = 1/M$.
In the \gls{VEP} algorithm, the messages between the variable and factor nodes are projected on Gaussian distributions. At auto-iteration $t$, we note $I_{V \rightarrow F}^t(x_k)\propto \mathcal{CN}(\overrightarrow{\mu_k}^t,\overrightarrow{\xi_k}^t)$ the messages from the \gls{VN}s to the \gls{FN}s, and $I_{F \rightarrow V}^t(x_k)\propto \mathcal{CN}( \overleftarrow{\mu_k}^t,\overleftarrow{\xi_k}^t)$ the messages from the \gls{FN}s to the \gls{VN}s. In addition, in Algorithm \ref{alg:VEP}, $\hat{\boldsymbol{\mu}}^t$ and $\hat{\boldsymbol{\xi}}^t$ refer to the mean and variance of the posterior distribution at auto-iteration $t$ respectively.

\begin{algorithm}[!ht]
\DontPrintSemicolon
  \KwInput{$\mathbf{H}$, $\mathbf{y}$, $\sigma^2$,$\Omega$}
 \KwInit{Set $\overleftarrow{\boldsymbol{\mu}}^{(0)} = 0$, $\overleftarrow{\boldsymbol{\xi}}^{(0)} = +\infty$ and $\forall k, q_0^0(x_k)=1/M$}  
  \For{t=1..T}
    {
    \KwVNU{\\
        $\hat{\mu}_k^t = \sum_{\alpha \in \Omega} q_0^{t-1}\left(x_k=\alpha \mid \mathbf{y}\right) \alpha_l$ \\
        $\hat{\xi}_k^t = \sum_{\alpha \in \Omega} q_0^{t-1}\left(x_k=\alpha \mid \mathbf{y}\right) |\alpha_l-\hat{\mu}_{k}^t|^2$\\
        
        $\frac{1}{\overrightarrow{\xi_k}^{t}}=\frac{1}{\hat{\xi}_k^{t}}-\frac{1}{\overleftarrow{\xi_k}^{t-1}}$\\
        $\frac{\overrightarrow{\mu_k}^{t}}{\overrightarrow{\xi_k}^{t}}=\frac{\hat{\mu}_k^{t}}{\hat{\xi}_k^{t}}-\frac{\overleftarrow{\mu_k}^{t-1}}{\overleftarrow{\xi_k}^{t-1}}$\\
        
        $\overrightarrow{\boldsymbol{\mu}}^t = \beta\overrightarrow{\boldsymbol{\mu}}^t + (1-\beta)  \overrightarrow{\boldsymbol{\mu}}^{t-1}$  $\overrightarrow{\boldsymbol{\xi}}^t = \beta\overrightarrow{\boldsymbol{\xi}}^t + (1-\beta) \overrightarrow{\boldsymbol{\xi}}^{t-1}$ \\
     }
     \KwFNU{\\
        Set $\mathbf{\Sigma}^{pri} = diag(\overrightarrow{\boldsymbol{\xi}}^t)$ and $\mathbf{C_y} = \mathbf{H} \mathbf{\Sigma}_k^{pri} (\mathbf{H})^H + \sigma^2 I$  \\

        $\overleftarrow{\xi_k}^{t} = (\mathbf{H}_k^H \mathbf{C_y}^{-1} \mathbf{H}_k)^{-1}- \overrightarrow{\xi_k}^{t}$ \\
        $\overleftarrow{\mu_k}^{t} = \overrightarrow{\xi_k}^ + \frac{\mathbf{H}_k^H \mathbf{C_y}^{-1} (\mathbf{y}-\mathbf{H}_k\overrightarrow{\mu_k}^)}{\mathbf{H}_k^H \mathbf{C_y}^{-1} \mathbf{H}_k}$
        }
        \KwPost{\\
        $ q_0^t(x_k|\mathbf{y}) = p_0(x_k)  \mathcal{CN}(x_{k},\overleftarrow{\mu}^t, \overleftarrow{\xi}^t)$
        }
    }
 
\caption{Vector Expectation Propagation}
\label{alg:VEP}
\end{algorithm}

In practice $\overrightarrow{\xi_k}^t$ may become negative during inference. To control this numerical instability, we assign $\overrightarrow{\xi_k}^{t} \leftarrow \overrightarrow{\xi_k}^{t-1}$ for all negative $\overrightarrow{\xi_k}^t$. Note also that only the matrix $\mathbf{C}_y$ in Algorithm~\ref{alg:VEP} shall be inverted once per auto-iteration, and $\mathbf{H}_k^H \mathbf{C}_y^{-1} \mathbf{H}_k$ is a scalar. $\mathbf{H}_k$ is the $k$-th line of matrix $\mathbf{H}$.

\gls{AMP} comes from a scalar representation of the received signal where each antenna at the base station is a \gls{FN}:
\begin{equation}
    q_0(\mathbf{x}| \mathbf{y}) \propto \prod_{k=1}^K q_0(x_k) \prod_{r=1}^{N_r} \prod_{k=1}^K q_{0}(x_k|y_r).  \label{eq:FactoqAMP}
\end{equation}
Again we set $\forall k, q_0(x_k)=p_0(x_k) = 1/M$.
In \gls{AMP}, approximations are made (see formulas (34)-(38) in \cite{zou2022conciseAMP}), which lead to considering only the mean and variance on the variable and factor nodes directly instead of the messages between the nodes. 
Since every receiving antenna is considered as a factor node in \gls{AMP}, this leads to the computation of $N_r$ means $z_r$ and variances $v_r$ at each auto-iteration. These are then used to compute the mean $\mu_k^{post}$ and variance $\Sigma_k^{post}$ of the posterior distribution of the symbol for user $k$. 
Algorithm \ref{alg:AMP} presents a Bayes-optimal \gls{AMP} for the graph representation based on \cite{zou2022conciseAMP, advancedNoma}. 

 \begin{algorithm}[!ht]
\DontPrintSemicolon
  \KwInput{$\mathbf{H}$, $\mathbf{y}$, $\sigma^2$, $\Omega$}
  \KwInit{Set $\forall r, v_{r}^0 = E_s$,  $z_{r}^0=y^r$ and $\forall k, q_o^0(x_k)=1/M$} 
  
  \For{t=1..T}
    {
    \KwVNU{\\
        $\hat{\mu}_k^t = \sum_{\alpha \in \Omega} q_0^{t-1}\left(x_k=\alpha \mid \mathbf{y}\right) \alpha_l$ \\
        $\hat{\xi}_k^t = \sum_{\alpha \in \Omega} q_0^{t-1}\left(x_k=\alpha \mid \mathbf{y}\right) |\alpha_l-\hat{\mu}_{k}^t|^2$
    }    
    \KwFNU{\\    
         $v_{r}^t = \Sigma_{k} |h_{r,k}|^2 \xi_{k}^t$ \\
        $z_{r}^t = \Sigma_{k} h_{r,k}\mu_{k}^t - \frac{v_{r}^t( y_r - z_{r}^{t-1})}{N_0+v_{r}^{t-1}}$ \\
        $ v_{r}^t = \beta v_{r}^t + (1-\beta)   v_{r}^{t-1}$ \\
        $ z_{r}^t = \beta z_{r}^t + (1-\beta)  z_{r}^{t-1}$ \\
    }
    \KwPost{\\
        $\Sigma_{k}^{post,t} = \left(\sum_{r=1}^{N_r} \frac{|h_{r,k}|^2}{\sigma^2+v_{r}^{t}}\right)^{-1} $\\
        $\mu_{k}^{post,t} = \mu_{k}^t+ \Sigma_{k}^{post,t} \sum_{r=1}^{N_r} \frac{h_{r,k}(y_r-z_{r}^t)}{N_0+v_{r}^{t}}$  \\
        $q_0^t(x_k|y) = p_0(x_k)  \mathcal{CN}(x_{k},\mu_{k}^{post,t},\Sigma_{k}^{post,t})$\\
    }
    }
 
\caption{Approximate Message Passing}
\label{alg:AMP}
\end{algorithm}

\section{GNN versus GRU aided detectors}

 In the preceding algorithms, it is possible to use a GNN to compute the posterior distribution for \gls{AMP} and \gls{VEP} respectively  \cite{he2023messageGAMPnet, kosasih2022graph}. The motivation behind the use of a GNN for this block is that the joint posterior probability distribution of the transmitted symbols is approximated in \gls{AMP} and \gls{VEP} by the product of $K$ independent Gaussian distributions. 
 The issue with this approximation is that if the variables are still correlated after the factor node update, then the hypothesis of independent Gaussian distribution does not hold, and thus, this approximation leads to performance degradation. We will now introduce the layer that was first proposed by \cite{scotti2020graph}.

The \gls{MU-MIMO} graph can be categorized as a complete bipartite graph, meaning that every factor node is connected to every variable node.
But for the \gls{GNN}, contrary to scalar message passing algorithms, the graph we consider is no longer based on $\mathbf{H}$ where the \gls{VN}s are the users and the \gls{FN}s are the antennas at the receiver side. Now the graph is based on $\mathbf{H} ^T\mathbf{H}$ and aims to extract the interaction between users. Similarly to the classical detectors presented before, the network iteratively updates the nodes on the graph. Its iteration index is noted $n$. 
The authors of \cite{velivckovic2023everything} present a unified view of \gls{GNN} and how to introduce different types of layers within it. The first step of each iteration is called the aggregation module. This step is written as:
\begin{equation}
    \mathbf{m}_k^{(t,n)} = \phi(\mathbf{u}_k^{(t,n)},\bigoplus_{j\neq k} \psi(\mathbf{u}_k^{(t,n)},\mathbf{u}_j^{(t,n)}))
    \label{eq:aggregMP}
\end{equation}
where $\phi,\psi$ are learnable layers such as dense networks, and $\bigoplus$ is an aggregation function such as a sum, mean, or min. Here we use the sum. \cite{scotti2020graph} proposed to add the information about the channel and received signal is added within $\psi$ with the variable $\mathbf{f}_{j,k} = [\mathbf{H}_k^T\mathbf{H}_j,\sigma^2]$. This vector is supposed to describe the interaction between user $j$ and $k$. Such a method is mentioned in \cite{battaglia2018relational}, where they mention that feeding hyperparameters to the network helps it to converge to a better solution. 
At auto-iteration $t$, network iteration $n$, and for any user $k$, $\mathbf{u}_k^{(t,n)}\in \mathbb{R}^{1\times N_u}$ are the features carrying the information about the node $k$, initialized by $\mathbf{u}_k^{(0,0)} = D_{in}([\mathbf{y}^T\mathbf{H}_k,\mathbf{H}_k^T\mathbf{H}_k,\sigma^2])$.
$D_{in}$ is a dense layer of size $N_u$, with $N_u=8$. 

We define $\mathbf{m}_k^{(n)}$, as the result of the aggregation step $\mathbf{m}_k^{(n)} = \sum_{j\neq k}\psi([\mathbf{u}_k^{(t,n-1)},\mathbf{u}_j^{(t,n-1)},\mathbf{f}_{j,k}])$. Where $\psi$ consists of three dense layers of size $N_{\phi_1}=64$, $N_{\phi_2}=N_{\phi_1}/2$ and $N_{\phi_3} = N_u$ with \gls{ReLU} activation functions.
Instead of using a dense layer for $\phi$ a \gls{GRU} is introduced followed by a dense layer $D_u$ of size $N_u$. \gls{GRU}s were introduced in natural language processing to add long-term dependency. Here the long-term dependency is over the auto and network iterations. The variable that carries this information is $\mathbf{g}_k^{(t,n)} = GRU([\mathbf{g}_k^{(t,n-1)} , \mathbf{m}_k^{(n)}, \mathbf{a}_k^{(t)} ])\in \mathbb{R}^{1\times N_{GRU}}$ where $\mathbf{a}_k^t = [\overleftarrow{\mu}^t_k,\overleftarrow{\xi}^t_k]$ for GEPNet and $\mathbf{a}_k^t = [\mu_{k}^{post,t},\Sigma_{k}^{post,t}]$ for GAMPNet. The dense layers within \gls{GRU} have of $N_{GRU}=64$. In conclusion equation \eqref{eq:aggregMP} becomes:
\begin{equation}
    \mathbf{u}_k^{(t,n)} = \phi(\mathbf{g}_k^{(t,n)},\bigoplus_{j\neq k} \psi(\mathbf{u}_k^{(t,n)},\mathbf{u}_j^{(t,n)},\mathbf{f}_{j,k}), \mathbf{a}_k^{(t)})
    \label{eq:aggregMP2}
\end{equation}

After $N$ iterations, the posterior distribution is estimated with  $q_{0}\left(x_{k}=\alpha \mid \mathbf{y}\right) = Softmax(D_{out}(\mathbf{u}_k^{(t,N)}))$. $D_{out}$ consists of 3 successive dense layers with \gls{ReLU} activation and size $N_{R_1}=64$, $N_{R_2}=N_{R_1}/2$, $N_{R_3} = M$. Algorithm \ref{alg:GNNmodule} summarizes the \gls{GNN} module.

\begin{algorithm}[!ht]
\DontPrintSemicolon
   
  \KwInit{$\mathbf{g}_k^{(0,0)} = 0$,  $\mathbf{u}_k^{(0,0)} = D_{in}([\mathbf{y}^T\mathbf{H}_k,\mathbf{H}_k^T\mathbf{H}_k,\sigma^2])$,
  $\mathbf{f}_{j,k} = [\mathbf{H}_k^T\mathbf{H}_j,\sigma^2]$ }

    \KwInput{$\mathbf{u}_k^{(t,0)}= \mathbf{u}_k^{(t-1,N)}$, $\mathbf{g}_k^{(t,0)} = \mathbf{g}_k^{(t-1,N)}$, $\mathbf{a}_k^t = [\overleftarrow{\mu}_k^t,\overleftarrow{\xi}_k^t]$,$\mathbf{b}_k^t = [\hat{\mu}_{k}^t,\hat{\xi}_{k}^t]$}
  
  \For{n=1..N}
    {
    
    $\mathbf{u}_k^{(t,n-1)} \leftarrow [\mathbf{u}_k^{t,n-1}, \mathbf{b}_k^t]$\\    
    $\mathbf{m}_k^{(n)} = \sum_{j\neq k}\psi([\mathbf{u}_k^{(t,n-1)},\mathbf{u}_j^{(t,n-1)},\mathbf{f}_{j,k}])$   \\  
    $\mathbf{g}_k^{(t,n)} = GRU([\mathbf{g}_k^{(t,n-1)} , \mathbf{m}_k^{(n)}, \mathbf{a}_k^{(t)} ])$ \\
    $\mathbf{u}_k^{(t,n)} = D_u(\mathbf{g}_k^{(t,n)})$ 
    }
    \KwPost{\\
    $q_{0}\left(x_k \mid \mathbf{y}\right) = Softmax(D_{out}(\mathbf{u}_k^{(t,n)}))$ \\
    }
\caption{GNN Module}
\label{alg:GNNmodule}
\end{algorithm}

In comparison with the state-of-the-art papers that use this \gls{GNN} module, we observed that adding another embedding at the beginning of each \gls{GNN} iteration helped to converge to a better solution. This embedding is defined as 
\begin{equation}
    \mathbf{u}_k^{(t,n-1)} \leftarrow [\mathbf{u}_k^{t,n-1}, \mathbf{b}_k^t]
\end{equation}
where $\mathbf{b}_k^t = [\hat{\mu}_{k}^t,\hat{\xi}_{k}^t]$ are the mean and variance of the posterior probability estimated from the previous auto-iteration.

The second contribution of this paper is the assumption that the computation of $\mathbf{m}_k^{(n)} = \sum_{j\neq k}\psi([\mathbf{u}_k^{(t,n-1)},\mathbf{u}_j^{(t,n-1)},\mathbf{f}_{j,k}])$ may not be needed and that the choice of whether it should be used or not depends on the detection algorithm used alongside the \gls{GNN} module.
The reason is that algorithms performing joint inference on antennas such as \gls{VEP} feed more accurate means and variances to the neural network than scalar detectors. So, since the inter-user interference is well handled during this update, it may not be needed to add it again within the \gls{GNN} module.

Algorithm \ref{alg:GRUmodule} presents the simplified \gls{GNN} module where we removed that aggregator. Note that, in this case, we can remove the term $\mathbf{b}_k$ since it is only used in the aggregation module.

\begin{algorithm}[!ht]
\DontPrintSemicolon
   
  \KwInit{$\mathbf{g}_k^{(0,0)} = 0$,  $\mathbf{u}_k^{(0,0)} = D_{in}([\mathbf{y}^T\mathbf{H}_k,\mathbf{H}_k^T\mathbf{H}_k,\sigma^2])$,
  $\mathbf{f}_{j,k} = [\mathbf{H}_k^T\mathbf{H}_j,\sigma^2]$ }

    \KwInput{$\mathbf{u}_k^{(t,0)}= \mathbf{u}_k^{(t-1,N)}$, $\mathbf{g}_k^{(t,0)} = \mathbf{g}_k^{(t-1,N)}$, $\mathbf{a}_k^t = [\overleftarrow{\mu}_k^t,\overleftarrow{\xi}_k^t]$}
  
  \For{n=1..N}
    {  
    $\mathbf{g}_k^{(t,n)} = GRU([\mathbf{g}_k^{(t,n-1)} , \mathbf{u}_k^{(n)}, \mathbf{a}_k^{(t)} ])$ \\
    $\mathbf{u}_k^{(t,n)} = D_u(\mathbf{g}_k^{(t,n)})$ 
    }
    \KwPost{\\
    $q_{0}\left(x_k \mid \mathbf{y}\right) = Softmax(D_{out}(\mathbf{u}_k^{(t,n)}))$ \\
    }
\caption{GRU based estimator}
\label{alg:GRUmodule}
\end{algorithm}

We now study the complexity of the different algorithms in terms of amount of multiplications. Table \ref{tab:complexity} summarizes the amount of multiplications per algorithm. Also $GRU[D_{input}, D_{output}]$ is the amount of multiplications for the \gls{GRU}, $GRU[D_{in}, D_{out}] = 2  D_{input}   + 2  D_{input}  D_{output} + 2  D_{input}  D_{output} + 2  D_{output}$. By removing the aggregator we save $2K((N_u+2)N_{phi_1} + N_{phi_2}N_{phi_1} + N_{phi_2}  N_u)$ multiplications in the module which is a significant gain in term of complexity. Although not tackled in this article, one could study if removing some dense layers to $\psi$ and $D_{out}$ causes performance degradation or not. The removal of some of them would lead to significant computational complexity reduction.

\begin{table*}[t]
\centering
\begin{tabular}{l|l|}
\cline{2-2}
                          & Multiplication amount                                                                                                                              \\ \hline 
\multicolumn{1}{|l|}{AMP} & $2KM + N_rK + N_r(K + 3) + 4N_r + KN_r + K(3N_r) + KM$                                                                                    \\ \hline
\multicolumn{1}{|l|}{EP}  & $2KM + 3K  2 + 4K + 2(KN_r)+N_r + N_r^3 + 2K + 3K + KM$                                                                                  \\ \hline
\multicolumn{1}{|l|}{GNN} & $K(3N_u + N_r + 2((N_u+2)N_{phi_1} + N_{phi_2}N_{phi_1} + N_{phi_2}  N_u) + GRU[N_u+2, N_{gru}] + (N_{gru}N_u))$                \\ \hline

\multicolumn{1}{|l|}{GRU estimator} & $K(3N_u + N_r + GRU[N_u+2, N_{gru}] + (N_{gru}N_u))$                \\ \hline

\end{tabular}
\caption{Computational complexity comparison}
\label{tab:complexity}
\end{table*}

\section{Simulation Results} 
\label{sec:evaluations}

Simulations were done with PyTorch and the code provided by the authors of GAMPNet and GEPNet on gitHub\footnote{https://github.com/hehengtao/AMP\_GNN and https://github.com/GNN-based-MIMO-Detection/GNN-based-MIMO-Detection}. We thank the author of the papers for sharing their implementation. The modulation is a Gray-mapped 16-QAM without a channel encoder. All simulations are done with perfect \gls{CSI}. During training, we randomly set $N_u=8$ or $N_u=16$ users with one antenna and $N_{BS}=16$ antennas at the \gls{BS}. We simulate a Rayleigh MIMO channel with i.i.d coefficients $h_{i,j} \sim \mathcal{CN}(0,1)$, \gls{SNR} is defined as 
\begin{equation}
    SNR=\frac{E||\mathbf{x}||_2^2}{E||n||_2^2}
\end{equation}

Minimal values for probabilities are $\epsilon=1e^{-8}$. For \gls{VEP} and \gls{AMP} parameters, we chose to set the amount of auto-iterations $T=10$ and a damping factor $\beta=0.7$. The amount of iterations in the network is $N=2$.

Training of the network uses the stochastic gradient descent method in conjunction with the Adam optimizer. We use the \gls{CCE} loss between the estimated symbols from the last turbo iteration and the transmitted symbol. The network is trained during 1000 epochs. In each epoch, 938 batches of 32 samples simulate the transmission. \gls{SNR} values are randomly drawn between $[10.0, 20.]$ if $N_t=8$ and $[17.5, 30.]$ if $N_t=16$. A learning rate of 0.001 is applied with a decaying factor of $0.91$ if the validation loss did not decrease after 50 epochs. The validation is done on 156 batches of 32 samples.

Figure \ref{fig:SER 16} presents the \gls{SER} for $N_t=N_{BS}=16$. "GAMPNet embedded" and "GEPNet embedded" stand for the implementation where we added the embedding $b_k$. "GAMPNet GRU" and "GEPNet GRU" stand for the implementation where we use %
Algorithm~\ref{alg:GRUmodule}. 
We observe that in the case of \gls{VEP}, we only have slight performance degradation by removing the aggregation. But with \gls{AMP}, the degradation is more significant. This validates our hypothesis which was that the need for the aggregation depends on the quality of 
the mean and variance estimation during the factor node update.
\begin{figure}[h]
    \includegraphics[width=0.5\textwidth]{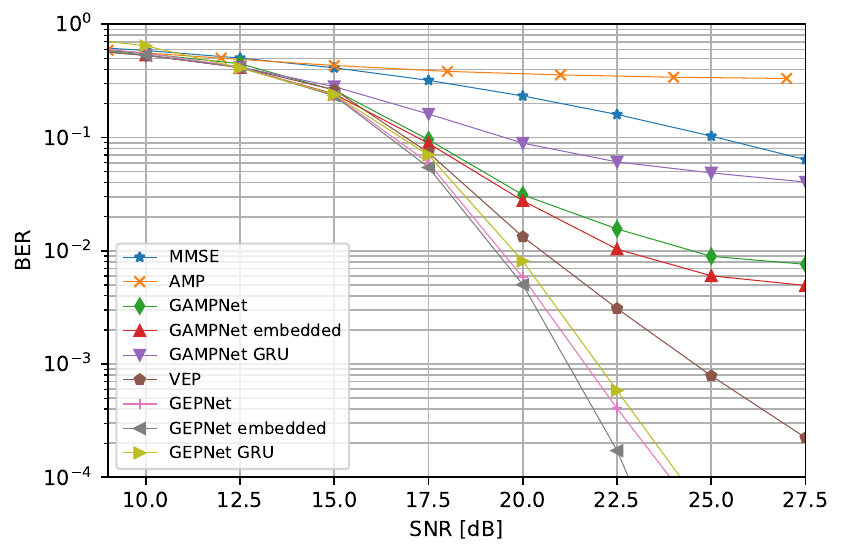}
    \caption{SER comparison for $32\times 32$ MU-MIMO with Rayleigh channel and perfect CSI with 16-QAM modulation}
    \label{fig:SER 16}
\end{figure}

\section{Conclusion and perspectives}
\label{sec:conclusion}

In this paper, we studied the use of \gls{GNN} to estimate a posteriori symbol distribution for iterative receivers. First, we proposed some improvements to the algorithm by adding an embedding that contains information on the current estimated distribution before the aggregation step in the neural network. Then, we showed that the aggregation step is not always needed and may be removed in some cases. Indeed we observed that with more effective and complex detectors such as \gls{VEP}, this aggregation brings only minor gains compared to its use along \gls{AMP}. 

Future work will tackle the extension of this neural network-aided detector to the case of turbo receivers. This can be done while staying agnostic of the code through a priori \gls{MI} learning, see \cite{DUSerdar}, \cite{ExtGNN}.
Some other interesting points to study would be to analyze the %
performance with respect to the amount of iteration in the \gls{GNN} module for \gls{MU-MIMO}. Indeed, since we consider a complete bipartite graph in \gls{MU-MIMO}, it is possible that only one iteration is enough since it already exploits the interaction between every node. But if we consider communication schemes, represented by sparse graphs such as \gls{SCMA} for example, more iterations should be needed to extract the interaction between users fully.

\enlargethispage{3\baselineskip}
\bibliographystyle{IEEEtran}
\bibliography{IEEEabrv,main}

\end{NoHyper}
\end{document}